\documentclass{article}
\usepackage{spconf,amsmath,graphicx}
\usepackage{subcaption}
\usepackage{booktabs}
\usepackage{multirow}
\usepackage{tabularx}
\usepackage{graphicx}
\usepackage{amssymb}
\usepackage{float}

\usepackage{enumitem}
\setlist{nosep, leftmargin=14pt}

\title{Automated 2D/3D Fluoroscopic Registration for Joint Kinematics Using Fluoroscopic-to-DRR Translation}
\name{
Jinhao Wang$^{1}$ \quad
Xia Li$^{2}$ \quad
Raphael Surbeck$^{1}$ \quad
Sa\v{s}a \'Cukovi\'c$^{1}$ \quad
William R. Taylor$^{1}$ \thanks{Corresponding author: bt@ethz.ch}
}

\address{
$^{1}$Laboratory for Movement Biomechanics, Institute for Biomechanics, ETH Zurich, Switzerland \\
$^{2}$Institute for Machine Learning, ETH Zurich, Switzerland
}

\makeatletter
\def\ps@isbirights{%
  \let\@oddhead\@empty\let\@evenhead\@empty
  \def\@oddfoot{\parbox[t]{\textwidth}{\normalfont\fontsize{8}{9}\selectfont\raggedright
    \textbf{IEEE ISBI 2026}\enspace https://doi.org/10.1109/ISBI61048.2026.11515943\\
    \copyright~2026 IEEE. Personal use of this material is permitted. Permission from IEEE must be obtained for all other uses, in any current or future media, including reprinting/republishing this material for advertising or promotional purposes, creating new collective works, for resale or redistribution to servers or lists, or reuse of any copyrighted component of this work in other works.\par}}%
  \let\@evenfoot\@oddfoot}
\makeatother
\begin{document}
\maketitle
\thispagestyle{isbirights}
\begin{abstract}
The effectiveness of 2D/3D model–image registration in X-ray imaging depends on the quality of fluoroscopic images acquired from single- or dual-plane systems. Registration accuracy, robustness, and capture range are strongly affected by noise, artefacts (e.g., sensors and markers), and the similarity between the digitally reconstructed radiograph (DRR) generated from the 3D model and the target X-ray image. Since most fluoroscopic experiments contain unavoidable, patient-specific noise and artefact occlusions, reconstructing DRRs directly from fluoroscopic images have been shown to improve registration performance to the level of synthetic or phantom images without requiring realistic X-ray simulation.

In this study, we reformulate fluoroscopic 2D/3D registration as a near mono-modal problem by translating fluoroscopic images to DRRs, hence enabling robust and fully automated registration, even under severe noise and artefact conditions.~A deep learning–based initialization module further automates the 2D/3D registration of the knee joint. When applied to single-plane fluoroscopic images of five knee joints, our method achieved an in-plane translation accuracy of 0.23 mm (5.27 mm out-of-plane) and a geodesic rotation accuracy of 0.67$^\circ$, demonstrating improved robustness and initialization stability compared with the original X-ray images.

\end{abstract}
\section{Introduction}
\label{sec:intro}
Accurate assessment of joint kinematics plays a critical role in biomechanical and musculoskeletal research. Fluoroscopic imaging has become a key technology for investigating articular contact mechanics, joint motion patterns, and functional recovery \cite{postolkaTibiofemoralKinematicsHealthy2020,postolkaISBClinicalBiomechanics2022}. Unlike indirect observation techniques such as optical motion capture, which is subject to soft tissue artefacts, fluoroscopy enables direct visualization of skeletal motion and provides time-series X-ray images from which 3D kinematics can be inferred. However, the conventional 2D/3D rigid image registration of fluoroscopic sequences is highly labor-intensive and time-consuming when performed manually. To address this, automated registration methods have been explored using both model–image optimization approaches~\cite{chenOptimizationbasedBaselineRigid2024,Grupp} and deep learning–based frameworks~\cite{miaoRealtime2D3D2016,voglPersonalisedPoseEstimation2022,jensenJointTrackMachine2023,gopalakrishnanIntraoperative2D3D2024} for direct pose estimation or initialization.

Model–image registration generally aims to maximize the similarity between the target X-ray image and the digitally reconstructed radiograph (DRR) generated from a segmented 3D model. However, this approach faces challenges in complex fluoroscopic scenarios where skin markers, sensors, and soft tissues introduce pixel noise. Such interference creates a modality gap between real X-rays and DRRs, making iterative optimization unreliable. Deep learning–based methods that rely on anatomical landmarks or contour extraction~\cite{floodAutomatedRegistration3D2018} are similarly limited by this modality discrepancy. Although segmentation can partially overcome the modality gap through augmented training, it often loses critical intensity information necessary for precise pose estimation~\cite{jensenJointTrackMachine2023}.

Translating fluoroscopic images into DRR-like representations offers a promising approach to bridge the modality gap.~This method effectively converts a highly non-convex, multi-modal registration problem into a smoother mono-modal optimization, potentially improving both capture range, convergence stability and registration accuracy~\cite{aubertXRayDRRImages2023,jaganathanSelfSupervised2D3D2023a}. While this strategy has been explored in other anatomical contexts, its application to knee joint fluoroscopy remains limited, particularly for low-dose images affected by marker and sensor artefact. Building on a U-Net–based framework from previous work~\cite{aubertXRayDRRImages2023}, we developed a robust fluoroscopic-to-DRR translation method that learns to selectively preserve informative intensity patterns.~However, this baseline approach produced noticeable mosaicking artefacts that hinder registration accuracy. To address this issue, we introduced an additional super-resolution module to restore fine structural details and incorporated the revised \textit{Fluoro2DRR} network into a fully automated model–image registration pipeline. Validation on a knee joint dataset demonstrated that \textit{Fluoro2DRR} achieved high-fidelity DRR reconstruction while preserving geometric details essential for accurate pose estimation and model–image optimization.
\begin{figure*}[htb]
    \centering
    \includegraphics[width=0.8\linewidth]{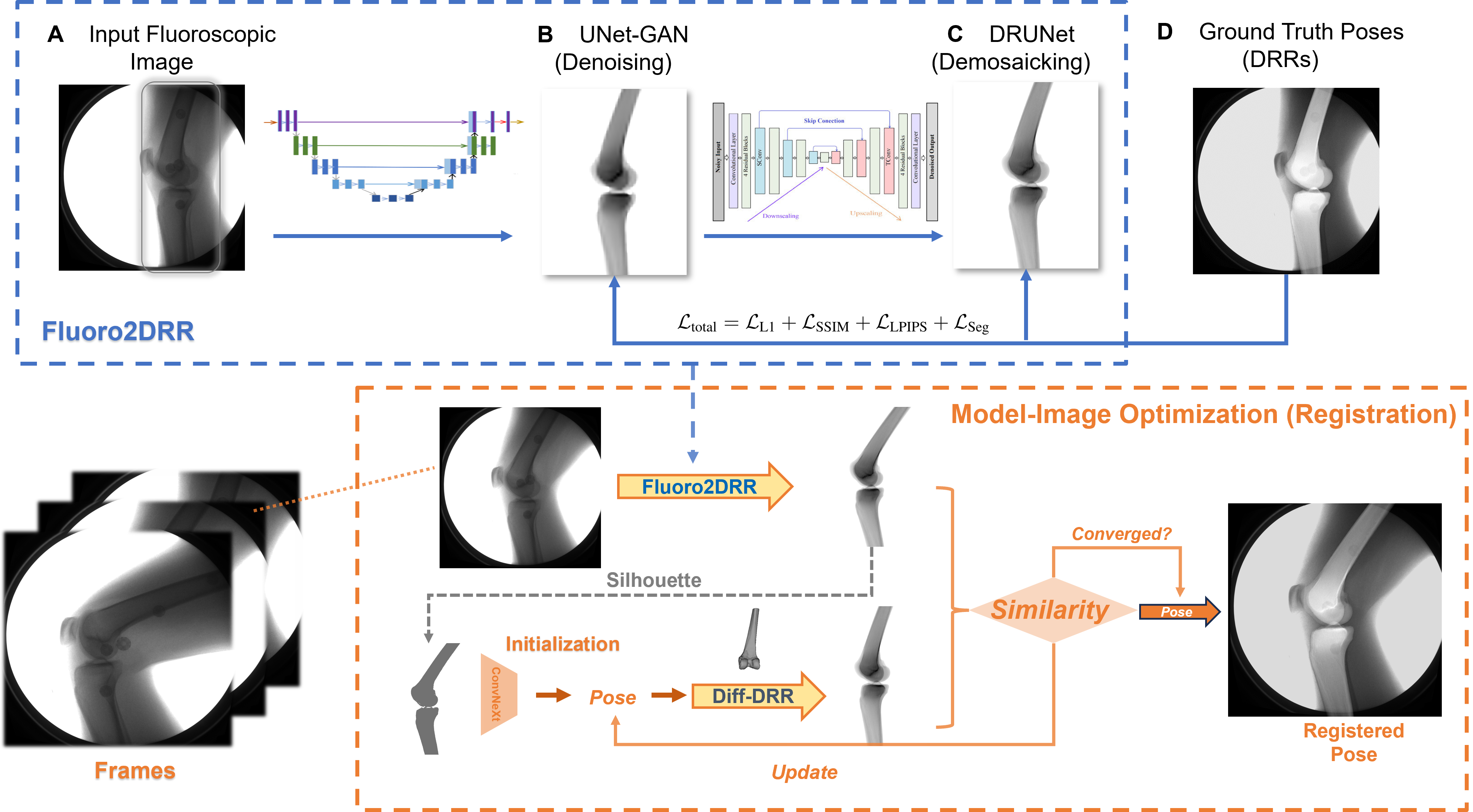}
    \caption{Overall pipeline of the proposed two-step DL-based registration. Fluoro2DRR (UNet-GAN → DRUNet) produces DRR-like images from XR; a pose regressor initializes 2D/3D registration, which is post-optimized by a differentiable renderer using Normalized and Gradient Cross Correlations to achieve sub-millimetre accuracy.}
    \label{fig:pipeline_overall}
\end{figure*}

\section{Method}
\label{sec:method}

\subsection{Single-plane fluoroscopic dataset}
A single-plane fluoroscopic dataset of tibiofemoral motion was collected from 28 healthy subjects performing daily activities such as squatting and level walking~\cite{postolkaTibiofemoralKinematicsHealthy2020, postolkaISBClinicalBiomechanics2022}.
The complete dataset includes 29,950 calibrated fluoroscopic images with corresponding intrinsic parameters and manually registered 3D poses.
All poses were refined using an automated registration algorithm~\cite{Grupp} followed by expert validation to ensure sub-millimetre accuracy.~The refined poses were subsequently used to generate ground-truth DRRs for modality translation.

\subsection{Differentiable Renderer}

A differentiable DRR generator was implemented using a soft-rasterization pipeline based on PyTorch3D~\cite{raviAccelerating3DDeep2020}.~The renderer simulates volumetric X-ray transmission with physics-inspired attenuation, allowing gradient propagation through both voxel intensities and projection geometry during optimization.~Soft rasterization~\cite{liuSoftRasterizerDifferentiable2019} was used for differentiable training, while hard rasterization was applied to generate accurate ground-truth DRRs for supervision.

\subsection{Network Structures and Training}
The proposed framework (Fig. \ref{fig:pipeline_overall}) comprises two main components for robust 2D/3D registration of fluoroscopic images. First, the \textit{Fluoro2DRR} network converts noisy, low-dose X-ray images into clean, DRR-like representations using a denoising UNet-GAN followed by a super-resolution restoration module \cite{aubertXRayDRRImages2023, jafariDRUNetEfficientDeep2020}. Second, a model-based optimization process, initialized from the translated image, iteratively updates the pose by minimizing a similarity-based loss function.

The fluoroscopic-to-DRR translation network consisted of two modules. First, the raw fluoroscopic image $\mathbf{I}_f$ was passed through a UNet-GAN to suppress soft-tissue noise and high-frequency artefacts (e.g., metallic markers and sensor reflections). Although the UNet generator effectively reconstructed coarse structures, it tended to blur the sharp cortical bone boundaries essential to accurate 2D/3D registration. The output exhibits checkerboard-like aliasing artefacts caused by upsampling and adversarial training, which we refer to as \textbf{mosaicking} in this work.
To address this issue, a second module, the \textbf{Dense Residual U-Net (DRUNet)}, was employed to restore structural details and remove mosaicked artefacts, thereby improving spatial consistency with the ground-truth DRR $\mathbf{I}_{\text{DRR}}$.

The overall training objectives of both UNet-GAN and DRUNet have combined pixel-to-pixel, structural, perceptual, and segmentation-based loss terms ($\mathcal{L}$):

\begin{equation}
\mathcal{L}_{\text{total}} =
\mathcal{L}_{\text{L1}}
+ \mathcal{L}_{\text{SSIM}}
+\mathcal{L}_{\text{LPIPS}}
+  \mathcal{L}_{\text{Seg}}.
\label{eq:loss_total}
\end{equation}

Here, $\mathcal{L}_{\text{L1}}$ denotes the mean absolute error between the predicted DRR $\hat{\mathbf{I}}_{\text{DRR}}$ and the ground truth $\mathbf{I}_{\text{DRR}}$, while $\mathcal{L}_{\text{SSIM}}$ and $\mathcal{L}_{\text{LPIPS}}$ encourage structural and perceptual consistency.

A segmentation constraint $\mathcal{L}_{\text{Seg}}$ was further applied to the binarized DRRs to ensure accurate bone–implant delineation:
\begin{equation}
\mathcal{L}_{\text{Seg}} = \| B(\hat{\mathbf{I}}_{\text{DRR}}) - B(\mathbf{I}_{\text{DRR}}) \|_1,
\label{eq:loss_seg}
\end{equation}
where $B(\cdot)$ denotes a binarization operator isolating high-density regions. The ground-truth DRR $\mathbf{I}_{\text{DRR}}$ was generated using our differentiable renderer with ground-truth poses for accurate projection supervision.
The \textit{Fluoro2DRR} networks were trained using the AdamW optimizer
with an initial learning rate of $1\times10^{-4}$, batch size of 8,
and cosine annealing schedule for 100 epochs.
All models were implemented using PyTorch and trained on one NVIDIA RTX 4090 GPU. The trainings of Fluoro2DRR took about 50 and 10 hours for each module (UNet-GAN and SR) respectively, and the full registration converges within 250 iterations in under 30 seconds, comparable to conventional optimization-based pipelines.~Images were normalized and augmented by random flipping, intensity jittering, and additive Gaussian and salt-and-pepper noise to improve robustness against illumination variation and imaging artefacts.

\subsection{Pose Initialization}

After image translation, initial pose estimation was performed using a pretrained pose regressor following~\cite{voglPersonalisedPoseEstimation2022}.
This network was trained on bone silhouettes generated by a differentiable surface renderer~\cite{Jinhao_veriserum}, using perturbed ground-truth poses to improve convergence speed and generalization.
The translated (de-mosaicked) fluoroscopic images were binarized to obtain segmentation masks, which were then input to the regressor for pose estimation.
The predicted poses served as initialization for the subsequent optimization-based registration step.

\subsection{2D/3D Pose Registration}

The final 2D/3D registration was formulated as an iterative pose optimization problem initialized from the regressor output.
Each fluoroscopic image was first translated into a DRR-like representation via the \textit{Fluoro2DRR} network and then refined through differentiable rendering.
The optimization minimized a hybrid similarity loss between the translated and rendered DRRs:
\begin{equation}
\mathcal{L}_{\text{Sim}} = \mathcal{L}_{\text{NCC}} + \mathcal{L}_{\text{GCC}},
\end{equation}
where $\mathcal{L}_{\text{NCC}}$ and $\mathcal{L}_{\text{GCC}}$ represent normalized cross-correlation and gradient cross-correlation, capturing both global intensity and local edge alignment.
Pose parameters were iteratively updated using the AdamW optimizer until convergence. Finally, the optimized poses were compared against the ground truth to assess registration accuracy.

\section{Experiments and Results}
\label{sec:enr}
The dataset was split subject-wise into training, validation, and test sets with a 6:2:2 ratio at the image level, ensuring no subject overlap across splits.
Testing images were strictly separated from all \textit{Fluoro2DRR} training samples.
All hyperparameters were optimized using only the validation set.

\subsection{Image translation (Fluoro2DRR)}

After the two-stage \textit{Fluoro2DRR} process, the network effectively reconstructed fluoroscopic images with realistic structures and intensity distributions around regions of interest (femur and tibia) while preserving fine anatomical details, resulting in high-fidelity DRR-like images (Table~\ref{tab:loss_comparison}).

\begin{table}[htbp]
\centering
\caption{Reconstruction performance of the \textit{Fluoro2DRR} network using cumulative loss combinations.
Each component loss is defined using
$\mathcal{L}_{\text{L1}}$,
$\mathcal{L}_{\text{SSIM}}$,
$\mathcal{L}_{\text{LPIPS}}$, and
$\mathcal{L}_{\text{Seg}}$.}
\label{tab:loss_comparison}
\small
\setlength{\tabcolsep}{2.5pt}
\begin{tabular}{cccc|cc|cc}
\toprule
\multicolumn{4}{c|}{\textbf{Loss}} &
\multicolumn{2}{c|}{\textbf{Femur}} &
\multicolumn{2}{c}{\textbf{Tibia}} \\
\cmidrule(lr){1-4} \cmidrule(lr){5-6} \cmidrule(lr){7-8}
$\mathcal{L}_{\text{L1}}$ & $\mathcal{L}_{\text{SSIM}}$ & $\mathcal{L}_{\text{LPIPS}}$ & $\mathcal{L}_{\text{Seg}}$ &
\textbf{PSNR (dB)} & \textbf{SSIM} & \textbf{PSNR (dB)} & \textbf{SSIM} \\
\midrule
\checkmark &  &  &  & 28.35 & 0.911 & 27.42 & 0.905 \\
\checkmark & \checkmark &  &  & 29.14 & 0.924 & 28.23 & 0.918 \\
\checkmark & \checkmark & \checkmark &  & 29.63 & 0.929 & 28.54 & 0.922 \\
\checkmark & \checkmark & \checkmark & \checkmark & \textbf{31.07} & \textbf{0.946} & \textbf{30.12} & \textbf{0.939} \\
\bottomrule
\end{tabular}
\end{table}

The inclusion of all loss components substantially improved both structural consistency and perceptual realism, demonstrating that pixel-, feature-, and anatomy-based supervision jointly contribute to high-quality fluoroscopic reconstruction.

\subsubsection{Super Resolution (De-mosaicking)}
\begin{figure}[htb]
    \centering
    \includegraphics[width=0.8\linewidth]{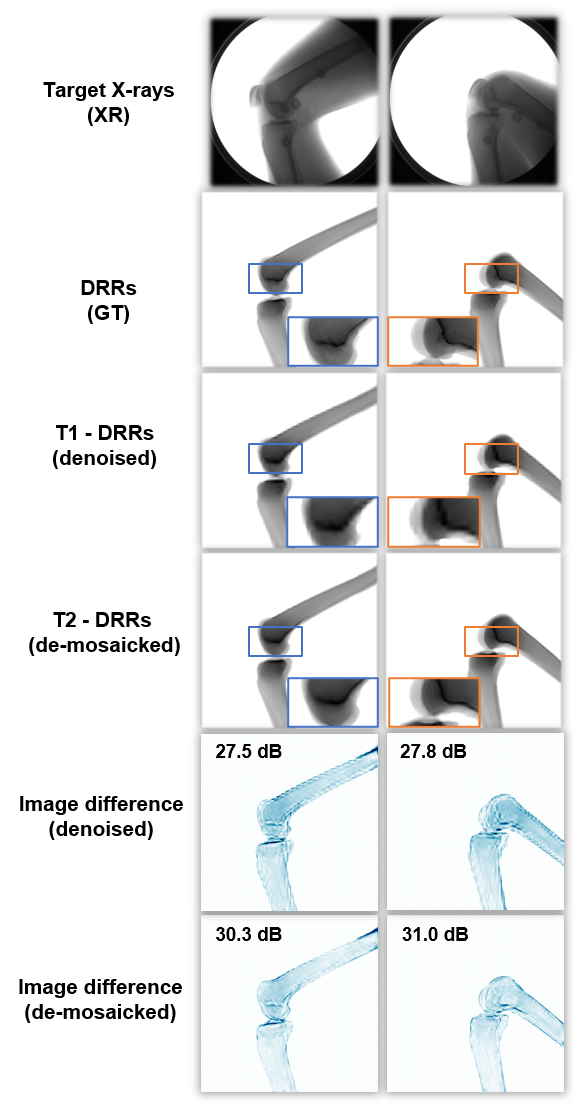}
    \caption{Example translation results on knee fluoroscopic images. De-mosaicked translation best preserved edge details and suppressed aliasing and mosaicking.}
    \label{fig:translation_results}
\end{figure}

We evaluated three state-of-the-art super-resolution networks capable of simultaneous enhancement and restoration for the de-mosaicking stage (Table~\ref{tab:sr_improvement}).
All networks effectively recovered bone edge details and reduced aliasing in fluoroscopic images.
While SR-ResNet provided minor metric improvements, DRUNet achieved the highest gains in both PSNR and SSIM, indicating superior structural recovery performance.
Figure~\ref{fig:translation_results} shows representative results, where denoising removed skin markers and soft tissues, and the super-resolution module restored lost fine bone details. The resulting images exhibited reduced modality discrepancy after \textit{Fluoro2DRR} translation.
\begin{table}[htbp]
\centering
\caption{Improvement of different super-resolution networks on fluoroscopic image enhancement.
Metrics are reported as $\uparrow$PSNR (dB) and $\uparrow$SSIM for average improvements.}
\label{tab:sr_improvement}
\small
\setlength{\tabcolsep}{11pt}
\begin{tabular}{l|cc}
\toprule
\textbf{Super-Resolution Network} & $\uparrow$\textbf{PSNR (dB)} & $\uparrow$\textbf{SSIM} \\
\midrule
SR-ResNet~\cite{ledigPhotoRealisticSingleImage2017} & +2.14 & +0.024 \\
DRUNet ~\cite{jafariDRUNetEfficientDeep2020} & \textbf{+3.39} & \textbf{+0.038} \\
NAFNet~\cite{chenSimpleBaselinesImage2022} & +3.07 & +0.035 \\
\bottomrule
\end{tabular}
\end{table}

\subsection{Registration Results}
Adding the de-mosaicking module significantly improved registration accuracy compared to using the UNet-only translation model.
Table~\ref{tab:registration_accuracy} summarizes the performance for different input modalities.
Translation error ($\Delta T$, in mm) and geodesic rotation error ($\Delta R_g$, in degrees) were computed as the mean absolute differences from ground truth poses,
while the success rate (SR) represents the proportion of cases achieving sub-millimetre accuracy.
For fair comparison, all cases used the same initialization and identical optimization parameters.

\begin{table}[htbp]
\centering
\caption{Registration accuracy of femur and tibia for different input modalities (XR: X-ray, T1: denoised translation, T2: de-mosaicked translation).}

\label{tab:registration_accuracy}
\small
\setlength{\tabcolsep}{5.8pt}
\begin{tabular}{l|l|ccc|c|c}
\toprule
\textbf{Anatomy} & \textbf{Input } & $\Delta$T$_x$ & $\Delta$T$_y$ & $\Delta$T$_z$ & $\Delta R_g$ & \textbf{SR (\%)} \\
\midrule
\multirow{3}{*}{Femur}
 & XR & 3.12 & 3.48 & 8.26 & 8.47 & 55.3 \\
 & T1 & 0.36 & 0.39 & 6.58 & 0.96 & 96.1 \\
 & T2 & \textbf{0.23} & \textbf{0.25} & \textbf{5.27} & \textbf{0.67} & \textbf{97.0} \\
\midrule
\multirow{3}{*}{Tibia}
 & XR & 2.84 & 3.15 & 9.97 & 7.53 & 54.7 \\
 & T1 & 0.40 & 0.42 & 4.61 & 1.02 & 95.8 \\
 & T2 & \textbf{0.24} & \textbf{0.26} & \textbf{3.28} & \textbf{0.71} & \textbf{97.2} \\
\bottomrule
\end{tabular}
\end{table}

\section{Discussion}
Under identical initialization, the highest registration accuracy was achieved using de-mosaicked images (T2), reaching 0.23~mm in translation and 0.67$^\circ$ in rotation.
Disabling the super-resolution module (T1) led to an approximately 30\% reduction in accuracy, highlighting its importance in recovering fine structural details and maintaining geometric consistency.
The sub-millimetre registration success rate increased from 43\% (original X-ray) to over 96\% with both T1 and T2 inputs, demonstrating a substantial improvement in robustness to noise and an expanded capture range.
Although the denoising-only model achieved a comparable success rate, residual mosaicked artefacts resulted in slightly higher errors.

Out-of-plane translation errors remained the largest across all modalities, which is an inherent limitation of single-plane fluoroscopic systems.
Direct comparison with recent learning-based pose regression methods was not considered due to differences in required training data, anatomical annotations, and evaluation protocols. Future work can compare other registration methods versus image translation methods under identical optimization settings.
Overall, the reconstruction quality achieved with the proposed pipeline outperforms that of using the UNet-only approach~\cite{aubertXRayDRRImages2023}.
Furthermore, the proposed translation pipeline markedly improves registration accuracy, robustness, and convergence range compared with the baseline fluoroscopic registration method~\cite{chenOptimizationbasedBaselineRigid2024,Grupp}.

\section{Conclusion}
\label{sec:conclusion}
We propose an automated registration framework addressing the challenging registration of low-dose fluoroscopy and noise-contaminated images.
By employing the \textit{Fluoro2DRR} translation network, the registration process achieved near mono-modality accuracy and robustness, improving success rates and enabling fully automated 2D/3D registration.
This approach reduces the manual effort required for 3D kinematic reconstruction and hence provides perspectives for improved efficiency in high resolution kinematic analyses \textit{in vivo}.

\section{Code and Data Availability}
The code and trained models for this study, as well as limited test data for validation purposes, will be made available upon reasonable request, subject to ethical approval and data use agreements.

\newpage
\section{Compliance with ethical standards}
\label{sec:ethics}
This study is a secondary analysis of previously collected fluoroscopic and CT data approved by the local ethics committees (KEK-ZH-Nr. 2016-00410; Charité EA4/069/06; ETH Zürich EK 2013-N-90).
All procedures in the original studies complied with the Declaration of Helsinki, and written informed consent was obtained from all participants.
Ethical approval was not required as no additional human subjects were involved in this study.

\bibliographystyle{IEEEbib}
\bibliography{refs}

\end{document}